\documentclass{article}
\usepackage{microtype,graphicx,subcaption,booktabs,xurl}
\usepackage[hyperfootnotes=false]{hyperref}

  \usepackage[preprint]{icml2027}
\usepackage{amsmath,amssymb,mathtools,amsthm}
\hypersetup{pdfsubject={Author preprint on real-time computer use}}

\newcommand{\adaptseeds}{94.53, 5.34 and 93.36}
\newcommand{\rowslevels}{%
Requested job & 3,050 & \textbf{16} & \textbf{266} \\
Other job & 14 & 14 & 14 \\
No write & 8 & 8 & 0 \\
\midrule
Total & 3,072 & 38 & 280 \\%
}

\newcommand{\rowscomparison}{%
OpenSkydive-9B preview & $\times43{,}649$ & 97.53 & 1.24 & 36.07 & 17.45 & 1.30 & 0.00 & 0.00 & 0.00 & 589.21 & 720.16 \\
SkyDuplex-4B & $\times21{,}056$ & 100.00 & 83.17 & 16.54 & 0.07 & 0.00 & 0.00 & 0.00 & 0.00 & 253.22 & 824.56 \\
Reflex-4B v3 & $\times20{,}586$ & 95.25 & 89.62 & 10.38 & 0.00 & 0.00 & 0.00 & 0.00 & 0.00 & 108.69 & 273.46 \\
Reflex-4B v5.0 & $\times20{,}586$ & 99.74 & 94.63 & 5.37 & 0.00 & 0.00 & 0.00 & 0.00 & 0.00 & 106.92 & 270.81 \\
UI-TARS-2B-SFT & $\times10{,}247$ & 95.51 & 100.00 & 0.00 & 0.00 & 0.00 & 0.00 & 0.00 & 0.00 & 1,043.81 & 1,326.08 \\
MolmoWeb2-2B & $\times10{,}267$ & 100.00 & 15.85 & 81.22 & 1.04 & 0.07 & 0.00 & 0.00 & 0.00 & 21,498.85 & 126,832.63 \\
\midrule
Qwen3.5-0.8B & $\times3{,}957$ & -- & 100.00 & 0.00 & 0.00 & 0.00 & 0.00 & 0.00 & 0.00 & 53.80 & 55.81 \\
Qwen3-VL-2B & $\times9{,}869$ & -- & 100.00 & 0.00 & 0.00 & 0.00 & 0.00 & 0.00 & 0.00 & 34.51 & 36.17 \\
Qwen3-VL-8B & $\times40{,}668$ & -- & 62.63 & 34.34 & 0.65 & 0.07 & 0.65 & 0.07 & 0.00 & 35.23 & 146.02 \\
SmolVLM2-256M & $\times1{,}190$ & -- & 18.65 & 81.35 & 0.00 & 0.00 & 0.00 & 0.00 & 0.00 & 16.23 & 51.87 \\
\midrule
Reflex-4B v5.0 (40 turns) & $\times20{,}586$ & -- & 80.66 & 19.34 & 0.00 & 0.00 & 0.00 & 0.00 & 0.00 & 96.62 & 261.99 \\
\midrule
Acme IMPALA (BC, CPU) & $\times31$ & -- & 0.00 & 4.16 & 18.10 & 0.02 & 18.10 & 0.02 & 0.00 & 1.57 & 3.74 \\
SmolVLM2-256M + LoRA (4 ep.) & $\times1{,}190$ & -- & 0.00 & 0.00 & 18.98 & 1.02 & 18.98 & 1.02 & 0.00 & 19.04 & 51.76 \\
Qwen3-VL-2B + LoRA (2 ep.) & $\times9{,}869$ & -- & 0.04 & 0.00 & 78.42 & 64.41 & 78.42 & 64.41 & 55.30 & 18.24 & 47.24 \\
\textbf{Qwen3-VL-2B + LoRA (4 ep.)} & $\times9{,}869$ & -- & 0.00 & 0.00 & 98.96 & 97.96 & 98.96 & \textbf{97.96} & 93.92 & 18.92 & 50.36 \\
\textbf{TickCUA (3 GPU fits)} & $\times1$ & -- & 0.00 & 1.04 & 98.58 & 97.81 & 98.58 & \textbf{97.81} & 95.92 & 1.84 & 4.29 \\
\midrule
\textbf{TickCUA (CPU)} & $\times1$ & -- & 0.00 & 0.72 & 98.76 & 97.92 & 98.76 & \textbf{97.92} & 96.09 & 3.40 & 8.95 \\
\midrule
\multicolumn{12}{@{}l}{\emph{Confirmation on 512 new layouts. All six fitted networks fixed before rendering.}} \\
Qwen3-VL-2B + LoRA (4 ep.) & $\times9{,}869$ & -- & 0.02 & 0.00 & 99.42 & 98.86 & 99.42 & \textbf{98.86} & 96.29 & 19.37 & 50.63 \\
TickCUA (3 GPU fits) & $\times1$ & -- & 0.05 & 1.04 & 98.40 & 97.51 & 98.40 & \textbf{97.51} & 95.18 & 1.88 & 4.39 \\%
}
\newcommand{\rowsschedule}{%
Spaced & 11 & 97.84$\pm$0.63 & 98.14$\pm$1.36 \\
Adjacent & 8 & 81.82$\pm$24.41 & 98.07$\pm$1.38 \\
Sort twice & 13 & 97.31$\pm$0.37 & 98.14$\pm$1.36 \\
\midrule
Word only & 11 & 97.57$\pm$1.15 & 86.88$\pm$2.74 \\
Fixed dash & 11 & 93.96$\pm$1.78 & 79.03$\pm$3.37 \\
State icon & 11 & 98.06$\pm$0.42 & 98.72$\pm$1.00 \\
\midrule
Short & 11 & 96.53$\pm$1.39 & 98.38$\pm$0.80 \\
Idle & 11 & 96.53$\pm$1.39 & 98.38$\pm$0.80 \\
Counter & 71 & 35.19$\pm$23.59 & 98.15$\pm$0.40 \\
\midrule
Centered & 11 & 96.94$\pm$0.63 & 98.44$\pm$0.78 \\
Left 15 px & 11 & 95.83$\pm$1.27 & 0.00$\pm$0.00 \\
Right 15 px & 11 & 97.07$\pm$1.03 & 0.00$\pm$0.00 \\%
}
\newcommand{\rowsresponse}{%
Remove gaps between alerts & $\mathbf{-16.02}$ & $-0.08$ \\
Replace a dash with a status icon & $+4.10$ & $\mathbf{+19.69}$ \\
Add a clock during a minute of waiting & $\mathbf{-61.34}$ & $-0.23$ \\
Shift names 15 px after sorting & $-0.49$ & $\mathbf{-98.44}$ \\%
}

\newcommand{\rowsdelivery}{%
TickCUA & 384 & 192 & 339 & 62.3 & 105.2 \\
Qwen 2B & 379 & 187 & 24 & 142.6 & 184.8 \\%
}

\newcommand{\rowsviews}{%
No key loss & 99.82 & 73.99 & 23.11 & 51.76$\pm$7.27 \\
Across sort & 99.74 & 99.88 & 0.28 & 98.14$\pm$0.87 \\
Same view & 99.65 & 99.83 & 0.35 & 98.41$\pm$0.66 \\
Stills only & 99.71 & 99.75 & 0.35 & 97.92$\pm$0.68 \\%
}
\newcommand{\rowskeys}{%
1 & 21,706 & 20.00 & 86.72 & 96.45$\pm$0.29 & 11.84 \\
2 & 21,698 & 27.49 & 78.26 & 96.94$\pm$0.11 & 15.65 \\
4 & 22,086 & 43.16 & 97.92 & 97.83$\pm$0.20 & 8.74 \\
8 & 22,214 & 74.08 & 98.05 & 97.94$\pm$0.24 & 8.77 \\
FP32 & 22,258 & 258.81 & 98.05 & 97.94$\pm$0.24 & 8.76 \\%
}

\newcommand{\rowsapps}{%
Qwen, job lists & 31.38 & 35.29 & 17.51 & 17.97 \\
Qwen, per app & 2.02 & 1.04 & 10.68 & 10.94 \\
TickCUA, per app & 95.38 & 2.60 & 88.48 & 76.43 \\%
}
\newcommand{\rowserrors}{%
No key loss & 28 & 3,995 & 7,098 & 7,409 \\
Across sort & 40 & 19 & 86 & 285 \\
Same view & 53 & 26 & 109 & 244 \\
Stills only & 45 & 38 & 108 & 319 \\%
}
\newcommand{\rowswidths}{%
0.034$\times$ & 84 & 22 & 73 & 1.17 & 3.65 & 0.20 & 0.13 \\
0.084$\times$ & 82 & 24 & 72 & 0.13 & 7.81 & 0.00 & 0.00 \\
0.273$\times$ & 95 & 11 & 85 & 0.13 & 19.66 & 0.00 & 0.00 \\
1$\times$ & 96 & 8 & 88 & 0.00 & 25.65 & 0.20 & 0.00 \\
3.856$\times$ & 96 & 15 & 83 & 0.00 & 14.97 & 0.00 & 0.00 \\%
}
\icmltitlerunning{TickCUA: A Real-Time Computer-Use Agent with 0.2M Parameters}

\newcommand{\projectLinks}{\small\href{https://sunggukcha.github.io/tickcua/}{\textbf{Interactive demo}\enspace\texttt{sunggukcha.github.io/tickcua/}}\quad\textperiodcentered\quad\href{https://huggingface.co/sungguk/TickCUA-0.2M}{\textbf{Code, data and weights}}}
\newcommand{\openingplot}{%
\begin{minipage}{\textwidth}
\centering
{\projectLinks}\par\medskip
\includegraphics[width=\linewidth]{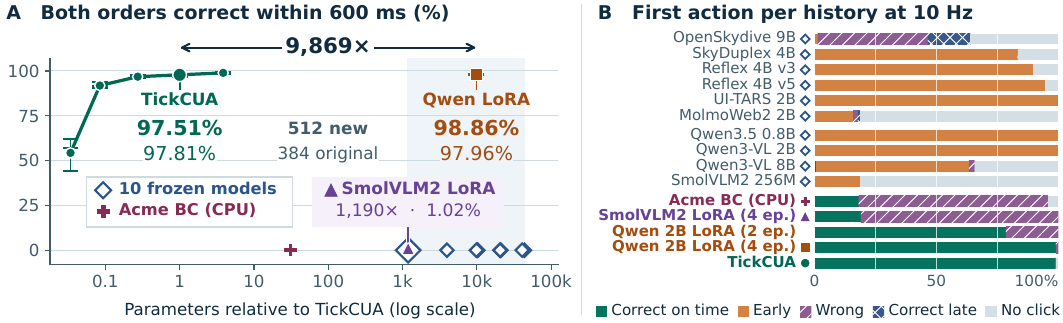}
\captionsetup{hypcap=false}
\captionof{figure}{\textbf{Real-time control across four orders of magnitude.} A. Circles vary TickCUA width. Diamonds mark frozen models (some overlap). Four-epoch LoRA fits use a square for Qwen and a triangle inside the frozen diamond for SmolVLM2. Bars span three fits, with ticks for each and a marker at the mean. B. First non-wait action per history, or no click. Both panels use 384 exploratory layouts. Bold rates in A compare three fixed fits per policy on 512 new layouts ($4$ commands, $2{,}048$ pairs per fit).}
\label{fig:scale}
\end{minipage}}
\begin{document}

\twocolumn[
\icmltitle{TickCUA: A Real-Time Computer-Use Agent with 0.2M Parameters}
  \begin{icmlauthorlist}
  \icmlauthor{Sungguk Cha}{}
\end{icmlauthorlist}
\icmlcorrespondingauthor{Sungguk Cha}{\mbox{\href{mailto:sungguk@lguplus.co.kr}{sungguk@lguplus.co.kr}}}
\icmlkeywords{computer use, visual control, real-time inference, streaming perception}
\par\medskip
\openingplot
\vskip 0.15in
]
\printAffiliationsAndNotice{Training examples and a model trace appear in Appendix~\ref{app:examples}}

\begin{abstract}
TickCUA is a real-time computer-use agent with just 0.2M parameters. Given one of four commands on a fixed-column job list, it watches the screen at 10\,Hz on one CPU core, remembers a brief alert and finds the right job after sorting. In live Chromium trials with two inference threads, it opens 1,151 of 1,152 requested reports. We train TickCUA and Qwen3-VL-2B on the same 256 lists, giving TickCUA extra position, event, identity and memory labels. We test on 512 new lists. In each of 2,048 pairs, reversing the alerts changes the correct click on an identical final screen. Across three fits, TickCUA solves both orders within 600\,ms of activation in 97.51\% of pairs, compared with 98.86\% for Qwen. TickCUA uses $1/9{,}869$ as many parameters and averages 1.89\,ms per matched frame on the GPU, compared with 19.37\,ms for Qwen.
\end{abstract}
\section{Introduction}

\emph{Open the report for the first build that fails.} The user gives this instruction once. At 10\,Hz, a computer-use agent (CUA) watching the build for one minute makes 600 decisions. How large a model does it need to run that often?

Missing even one screen can change the answer. On our live Chromium page, halving the capture rate from 10 to 5\,Hz costs just two of 384 reports when alerts last 200\,ms. When alerts last 100\,ms, the same change cuts successes from 383 to 192.

Today's CUAs navigate applications \cite{qin2025uitars,xie2024osworld}, monitor events \cite{su2026nightwatch} and react as screens change \cite{hu2026duplexgui,openai2026skydive}. FlashCUA overlaps capture and inference to speed up general vision-language models (VLMs) \cite{aggarwal2026flashcua}. We ask a complementary question. Once the goal is clear, how much of a general model's capacity does continuous execution require?

\textbf{A 0.2M-parameter agent suffices for this loop.} We give TickCUA one of four commands on a fixed-column job list. From that point on, it sees only RGB frames. It decides what to remember, when to wait and where to click.

\begin{figure*}[t]
\centering
\includegraphics[width=\textwidth]{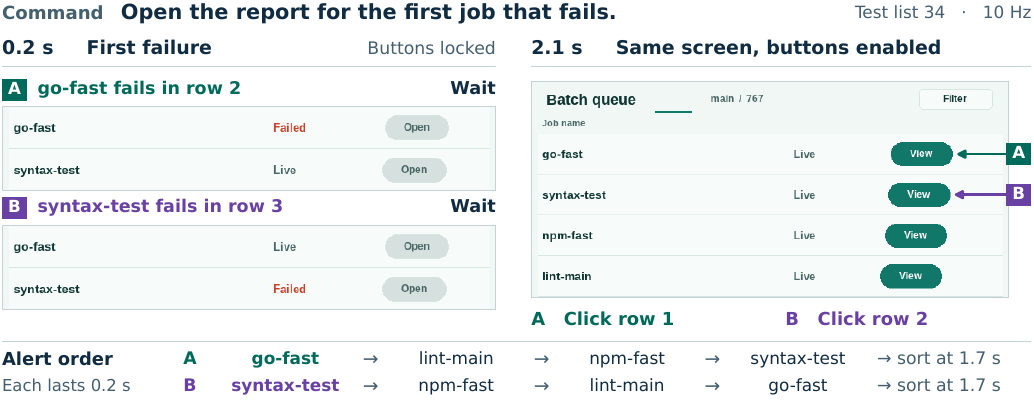}
\caption{\textbf{One command, two correct clicks.} Crops from our synthetic test set. Both \texttt{go-fast} and \texttt{syntax-test} fail. The other two jobs pass. Each alert disappears before the next. The arrows mark TickCUA's first click in each run. The model receives a command ID and full RGB frames.}
\label{fig:sample}
\end{figure*}

In Figure~\ref{fig:sample}, \texttt{go-fast} fails first in A and \texttt{syntax-test} in B. Clicking either job now would be premature. By the time the buttons activate, both jobs have moved and all evidence of failure has disappeared. The same final image requires a click on row one in A and row two in B. A pair counts only if the agent gets both right within 600\,ms of activation.

What must survive from alert to click? A learned writer saves one visual key for the job's name. A pointer finds it among the names now visible. The key takes 32 bytes in transit and 256 bytes in memory whether the wait lasts a second or a minute.

This design predicts that a ticking clock should leave the agent undisturbed, yet moving a name by one pixel could break the match. We test both predictions and show how to learn a key that tolerates motion.

We make three contributions.\nopagebreak
\begin{itemize}
\item \textbf{Real-time computer use at $1/9{,}869$ the size.}
With task-specific supervision, TickCUA trails tuned Qwen3-VL-2B by 1.35 points on 512 new lists at under a tenth of its mean GPU service time (Figure~\ref{fig:scale}). One CPU core handles 16 staggered streams of decoded frames at 10\,Hz with the same pair score as one.
\item \textbf{A test of timely action beyond pointing.}
Six public agents each hit over 94\% of named buttons yet solve no timed pair through our interfaces. Reversing alerts tests this distinction on identical final screens.
\item \textbf{Learning online control from still images.}
Trained on 1,792 unordered screens, three fits of our stills-only agent open 1,144/1,152 reports in Chromium with 200\,ms alerts.
\end{itemize}

\section{Related Work}

\paragraph{Small policies for computer use.}
Sikuli lets users specify actions with screenshots \cite{yeh2009sikuli}. MiniWoB ran at 12\,Hz \cite{shi2017wob}, and we count 0.94M parameters for a community ChaseCircle agent \cite{tritter2019miniwob}. SkyWiggle uses about 0.25M for keypad and menu tasks \cite{skywiggle2026loop}. At about 2\,Hz, CC-Net often missed flashes in Simon Says \cite{humphreys2022control}. Pix2Act excludes that task \cite{shaw2023pix2act}. We ask how small a policy can be while linking a brief event to a later action.

\paragraph{Acting as screens change.}
SeeClick locates a target given its description \cite{cheng2024seeclick}. ClickWise tests when an element is actionable \cite{park2026clickwise}. On dynamic GUIs \cite{liu2026dynamicgui}, agents insert observations \cite{li2026aoi} or plan while idle \cite{dong2026aapt}. DuplexOne coordinates speech and desktop actions \cite{cheng2026duplexone}. JoyTwin separates game planning from execution \cite{zhou2026joytwin}. We vary the size of the executor and charge for elapsed time \cite{li2020streaming,chen2026clocks}.

\paragraph{What the past determines.}
COG links memory to pointing \cite{yang2018cog}. Agents recall cues \cite{nie2026miniskydive} and track targets \cite{ding2026tempoground}. In Clicking the Past \cite{ding2026clicking}, one badge identifies the target and four histories share the last four frames. We combine shared endings \cite{yang2026twinpast} with order controls \cite{liu2024tempcompass,luan2026ordo}. Here two events qualify and their order selects the job.

\paragraph{Specializing the visual stream.}
NoScope trains small networks for video queries \cite{kang2017noscope}. ShowUI reduces visual tokens on GUIs \cite{lin2025showui}. Online models learn when to speak \cite{chen2024videollmonline} or encode motion and residuals \cite{hou2026adacodec,sarkar2026cope,yang2026mage}. TickCUA reuses computation across frames \cite{parger2022deltacnn,dutson2023eventful,li2026guiflow,wen2026streamdelta}. Inspired by neural audio codecs \cite{defossez2022encodec}, we transmit causal features and measure the cost of quantization in missed clicks.

\section{Paired Online Control}\label{sec:protocol}
\subsection{From a command to one click}
The command selects the first or last job to fail or pass. At each $576\times352$ RGB frame, the agent waits or acts. The first action ends the trial. Section~5 scores the selected row. In a live browser, the agent must open the requested report.

Each list contains four to seven uniquely named jobs. Four flash once each, two per outcome, for two ticks at 10\,Hz. One to four quiet ticks precede each alert, the sort and activation. Sorting moves every job. Activation enables all buttons. To succeed the first action must use an enabled input, select the right row and arrive by $t_{\rm activation}+600$\,ms. Of seven enabled ticks at most six allow positive processing time.

\subsection{Same images, different answers}
We reverse the four alerts in their time slots, keeping every image and its multiplicity fixed. The streams become identical at sorting, yet the target changes. \emph{Single} scores each history, \emph{Both} requires success in both orders and \emph{All 8} requires Both for all four commands. Thus 512 lists yield 4,096 histories, 2,048 pairs and 512 tests of All 8.

A policy given only the command and unordered frames sees the same input twice. A deterministic policy therefore solves at most half the histories and zero pairs. For independent draws from the same distribution, the two target probabilities sum to at most one and their product is at most $1/4$. These bounds apply to exact pairs.

\subsection{Data and uncertainty}
Screen demonstrations capture natural activity \cite{jian2026cuasuite}. We render synthetic lists to control event order exactly. We vary names, fonts, colors, spacing, toolbars, cursors and alert format (word, symbol or both). Seven images per list suffice for both streams (Appendix~\ref{app:examples}). No seed or image crosses splits. The 1,144 distinct training names cover 837/2,116 rows on 384 test lists and 1,138/2,820 on 512 new lists.

We selected the primary on 36 development lists before drawing the 384, then confirmed on 512 new lists. We bootstrap whole layouts (10,000 draws, 95\% percentile intervals for fixed fits). SD is across fits.

The demo includes weights, code, paired GPU traces and the RGB inputs in Figure~\ref{fig:sample}.

% method
\section{TickCUA}\label{sec:model}
TickCUA has 215,577 parameters. In Figure~\ref{fig:sample}, one changed row triggers a 45-byte update. The writer stores one key, ignores the later failure and keeps the key through sorting. The pointer matches the key at the new position (Appendix~\ref{app:examples}).

\subsection{A visual scan along the rows}
For RGB in $[-1,1]$, the encoder applies a stride-four $4\times4$ convolution then four $3\times3$ layers, the first halving width. Channels are 24, 32, 48, 48 and 64. A $1\times1$ layer gives an $88\times72\times16$ grid. All use batch normalization and SiLU without convolution bias.

Each head flattens fixed columns per grid row and applies a linear layer, layer normalization, SiLU and a linear output. Columns 0--29 give a position-sensitive unit key (128 hidden units, 64 outputs). Columns 30--50 predict blank, failure or success via 80 units. Columns 44--71 use 96 units for background, locked, enabled and $z$ giving $x=\mathrm{clip}(464+88z,0,575)$. For state softmax $(b,l,e)$, presence is $1-b$ and readiness $e/(l+e)$. For nine-row peak finding and ranking we subtract $10^{-7}u$ from presence at row $u$. Keep the top eight peaks with raw presence $\geq0.5$ in order of $y=4u+2$. The encoder has 212,887 parameters.

\subsection{Incremental observation and transmission}
Row $u$ sees pixel rows $4u-16$ to $4u+19$. Mark 32-pixel bands within 16 pixels of any change. Read 16 extra pixels above and below, merge overlaps, refresh central outputs and find peaks globally. Run densely at $\ge90\%$ coverage. Repeats skip vision but still send a header or periodic refresh. Frozen batch statistics and row-local heads preserve equivalence in exact arithmetic.

A five-byte header gives a 16-bit sequence number, format and refresh flag, row count and eight-bit change mask. Send all slots at reset and every 64th tick. Else send changed slots in order, truncating by count. Each carries four scores (presence, readiness, failure, success) rounded to $1/255$, two unsigned 16-bit coordinates and a key. For nonzero $k$,
\begin{equation}
 z_j = \operatorname{round}(7 k_j / \|k\|_\infty),\qquad
 \hat{k}=z/\max(\|z\|_2,\epsilon).
\end{equation}
Packing $z_j+7$ in four bits gives $5+40m_t$ bytes for $m_t$ slots. The sender caches RGB (608,256 bytes), 24,992 bytes of floats and record buffers. An ordered reliable link updates the reader's table every tick. Reset alone clears command memory.

\subsection{Writing and pointing}
Matching a stored feature to a new frame connects visual tracking \cite{bertinetto2016siamfc} and memory-based segmentation \cite{cheng2022xmem}. Here the command determines when to store a key.

Start with memory $h=0$ and occupancy $f=0$. Index commands as first failure, last failure, first success, last success. After every packet, even just a header, both heads score all present slots in the reconstructed table. Given scores $r_i$, the writer rates $[r_i,\mathrm{onehot}(q),f]$ against a zero logit for keeping memory. Copy the winning key into $h$ (64 decoded FP32 values, 256 bytes) and set $f=1$ on a write. The pointer then scores each row from
\begin{equation}
 (s_i,\ s_i-\max_{j\ne i}s_j,\ r_{i,\mathrm{ready}},\
     r_{i,\mathrm{present}},\ f),\quad s_i=h^\top\hat{k}_i .
\end{equation}
The runner-up defaults to $-1$. The gap measures ambiguity. Each scorer has two 32-unit SiLU layers and a scalar output (2,690 parameters together). Emit the winning row's coordinates or wait (logit zero). Ties prefer keep or wait, then the first slot. Neither head sees past coordinates.

\subsection{Training from scratch}
Each epoch pairs one pre-sort image (cycled) with one sorted image (locked or enabled) per layout, drawing from 1,792 images on 256 lists. Scale intensity by $0.92$--$1.08$ and translate vertically by up to three pixels. Rows within five pixels of a button center are foreground. Minimize
\begin{equation}
 L=L_{\rm state}+L_{\rm cue}+2L_x+L_{\rm id}.
\end{equation}
Average state cross-entropy over all rows, doubling foreground terms. On foreground take weighted mean cue cross-entropy (nonblank weight five, else one) and mean squared $x$ error $L_x$ in units of 88 pixels. For $L_{\rm id}$ symmetrize contrastive prediction \cite{oord2018cpc}. At button height $y$ take row $\lfloor(y+j)/4\rfloor$ with jitter $j$ uniform on integers $-3$ to 3. Each job chooses its counterpart on the same list in the other view (cosine logits scaled by 15). IDs define only these matches.

Train 40 epochs with AdamW (eight pairs per step, one cycle to 0.002, decay 0.01). Freeze vision and simulate packet quantization. Match each slot to the nearest button within ten vertical pixels, taking the first slot per job. Draw a uniform command and one of four shuffled alerts. Suppress each alert independently with probability 0.18 using a neutral view. At training time $f$ marks an earlier qualifying unsuppressed alert, even if missed. At test it marks an actual write. Teach a write for a detected qualifying alert if $f=0$ or asked for the last. Otherwise keep. In 21\% of draws substitute a sorted view and keep.

For pointing, use labels to select the first or last unsuppressed qualifying alert. Copy its matched slot's four-bit key after decoding, independently of the writer. Leave memory empty on a miss without substitution, or erase it with probability 0.10. On sorted lists (72\% enabled) zero matching slots with probability 0.17 if memory is occupied. Zero presence excludes a slot. Teach a click only for a stored key and surviving enabled match, else wait. Fit both heads by cross-entropy for 650 AdamW steps (batch 256 per head, rate 0.007 to 0.0006).

After setup the primary (\texttt{5fa6072}, seed 17, PyTorch 2.13) trained in 129.4\,s for vision (RTX 2080 Ti, BF16 autocast) and 1.03\,s for control (CPU, FP32). A repeat recovered every tensor. On eight Ryzen 9 7950X cores the recipe through evaluation takes 440\,s (1,504/1,536 untimed pairs).
% experiments
\section{Comparison on a Running Clock}\label{sec:comparison}
Table~\ref{tab:comparison} separates two questions. Can an agent hit a button when told its name? Can it infer the name from the stream and act in time? We test ten public checkpoints and a recurrent policy trained by behavioral cloning (BC).

\begin{table*}[t]
\caption{First actions at 10\,Hz. Size relative to TickCUA. Rates in \%. Named requires a button hit given its name (1,536 targets, up to four calls). Streams score the first row choice. Early means a locked press, Silent no press. Per layout, Early, Silent and Single use eight histories, Both four pairs, All 8 one group. Among policies trained on our data, only the primary (\texttt{5fa6072}, CPU) was fixed for this task before drawing the 384 layouts. Other fitted rows average three seeds. Times pool all inputs through termination. The abstract and Section~5.3 time matched inputs through activation.}
\label{tab:comparison}
\centering\small
\setlength{\tabcolsep}{1.2pt}
\begin{tabular*}{\linewidth}{@{\extracolsep{\fill}}lrrrrrrrrrrr@{}}
\toprule
& & Button & \multicolumn{2}{c}{First decision} & \multicolumn{2}{c}{No deadline} & \multicolumn{3}{c}{On time} & \multicolumn{2}{c}{ms/input} \\
\cmidrule(lr){3-3}\cmidrule(lr){4-5}\cmidrule(lr){6-7}\cmidrule(lr){8-10}\cmidrule(l){11-12}
Model & Size & Named & Early & Silent & Single & Both & Single & Both & All 8 & Mean & P95\\
\midrule
\rowscomparison
\bottomrule
\end{tabular*}
\end{table*}

\subsection{How we compare interfaces}
\paragraph{Pointers.}
OpenSkydive-9B preview \cite{approximatelabs2026openskydive}, SkyDuplex-4B \cite{traly2026skyduplex}, two Open-Skydive-Reflex releases \cite{reichert2026reflex}, UI-TARS \cite{qin2025uitars} and MolmoWeb2 \cite{sushko2026molmo} receive instructions on alerts, count, order, sorting and button states. All six decode every frame. A left press selects the nearest row vertically, breaking ties upward. Other presses fail.

UI-TARS sees up to five images. Reflex retains four of eight turns on rebuild. SkyDuplex sparsely updates visual tokens. We use OpenSkydive's action-only format (64 tokens, $1280\times720$ JPEGs, BF16 history) and time to proposal. MolmoWeb2 sees the current image and text history in Transformers without Flash Linear Attention.

\paragraph{Row selection.}
Qwen3.5-0.8B \cite{qwen2026small}, Qwen3-VL-2B and 8B Instruct \cite{bai2025qwen3vl} and SmolVLM2-256M \cite{marafioti2025smol} wait (0) or choose rows 1--7. Missing rows fail. Ties favor lower digits. No Qwen input mode solved a development pair. Tie-breaks chose dialogue for 0.8B and 2B and all changed images in one turn for 8B. SmolVLM2 uses dialogue (576-pixel long edge, bicubic, 320 tokens per image). All reuse \textsc{wait} on exact repeats.

\paragraph{Timing.}
After two warm-ups we process a 10\,Hz FIFO queue through action or seven enabled inputs. Delay includes backlog, reset, repeat checks, preprocessing, decoding and synchronization. It excludes loading, capture and dispatch. Untimed scores credit late answers on the same traces.

GPU runs use three host threads and greedy decisions. VLMs use text and BF16. TickCUA uses command IDs and FP32 (GPU vision, CPU reader). We use H100 and H200 except for frozen 0.8B and 2B Qwens and 40-turn Reflex (H100 only). We count deployed parameters once.

\subsection{Why a model that can point still misses}
Given a name, the six pointers hit 94.21--100\% on the first call (Named allows four). None solves a timed pair. Frozen Qwen3-VL-8B solves one, which it loses if ties favor a row over waiting.

\paragraph{Pressing too soon.}
UI-TARS presses on 3,052 initial screens. In Reflex v5 the first frame after an alert accounts for 4,372/23,636 locked inputs and 2,895/2,907 early clicks.

\paragraph{What does the queue cost?}
OpenSkydive gets 536 rows right but only 20 untimed pairs. MolmoWeb2 gets 32 rows right, all late. Its 4,096-token cap binds on 13,963 of 79,859 calls, accounting for 87\% of service time. These times include our serial adapters.

\subsection{Same layouts, different supervision}
Tuned Qwen3-VL-2B and SmolVLM2 keep one turn per change. Mean wait loss and final row loss count equally. LoRA \cite{hu2022lora} updates decoder $Q,K,V,O$ (rank 8, $\alpha=16$, 3.21M and 0.92M parameters). Each epoch has 2,048 histories, eight per AdamW step (5\% warm-up, cosine decay to 10\%). Merge for inference. TickCUA adds event, position, identity and memory labels.

We train Acme's IMPALA network \cite{espeholt2018impala,hoffman2020acme} on the same actions, passing the command in the initial previous-action slot. The best development setting ($96\times64$, eight epochs) solves only 3/3,072 training and 1/4,608 test pairs. This BC recipe fails even on its own data.

\paragraph{A stronger comparison.}
After two epochs Qwen scores \adaptseeds\% on the original test (seeds 17, 29, 41). We therefore compare two, four and eight epochs on 432 development pairs. Qwen solves 275, 407 and 406. SmolVLM2 solves 1, 4 and 4. Using Single to break ties, we select four epochs for each.

On 384 lists Qwen and the TickCUA refits (H100, \texttt{972daa5}, matching seeds, mixed BF16 training, PyTorch 2.10) solve 4,420 pairs in common. Qwen alone solves 94 vs.\ 87 for TickCUA, a 0.15 point lead [$-0.87$, 1.24].

\paragraph{Confirmation on new screens.}
We froze all six networks before rendering 512 new lists (Appendix~\ref{app:budget}) and alternated them on the same GPU. TickCUA solved 5,991/6,144 pairs to Qwen's 6,074. Qwen led by 1.35 points [0.52, 2.23] (0.98, 1.81, 1.27 by seed). TickCUA stayed silent 128 times and made 69 errors in 12,288 histories. Qwen made 71 errors and always acted. No hit was late. When both target names were unseen, mostly new combinations of familiar words, scores were 2,174 vs.\ 2,191 of 2,214.
After excluding nine histories with early actions, 295,675 matched inputs through activation average 1.89 vs.\ 19.37\,ms ($10.26\times$ [10.19, 10.33]). Changes including reset take 3.36 vs.\ 42.22\,ms (135,069 inputs). Repeats take 0.65 vs.\ 0.17\,ms.

\paragraph{How much smaller?}
SmolVLM2 has $1{,}190\times$ as many parameters. After tuning it acts on time in all 9,216 histories, solving 47 pairs (at most 386 if all 4,213 row ties favor the answer). On the 512 new lists it solves 67/6,144.

We vary convolutional and head widths by factors of $2,1/2,1/4,1/8$ with the reader and training schedule fixed. At $3.86$, $0.27$, $0.084$ and $0.034\times$ size, Both reaches 98.89, 96.77, 91.82 and 54.28\% on the original lists. Three more $0.27\times$ fits open 284/288 reports in Chromium (200\,ms alerts).

\paragraph{Could the policy simply count changes?}
Each original Qwen training dialogue includes ten waits. On 220 original lists ($\geq2$ quiet frames before sorting, $\geq2$ locked after), we move gaps before the alerts or briefly undo the sort. Both preserve the image multiset and release time (Table~\ref{tab:schedule}).

\begin{table}[t]
\caption{\textbf{A clock disrupts Qwen. A column shift disrupts TickCUA.} Change in timely pairs (percentage points) from a separate control per row. Bold marks the larger absolute change. Shifts average left and right. Appendix~\ref{app:changes} gives scores by condition.}
\label{tab:schedule}
\centering\small
\begin{tabular*}{\linewidth}{@{\extracolsep{\fill}}lrr@{}}
\toprule
Change to the stream & Qwen & TickCUA \\
\midrule
\rowsresponse
\bottomrule
\end{tabular*}
\end{table}

Neither policy acts on the locked eleventh turn in Sort twice. Adjacent alerts cost TickCUA two pairs through queue delays. Qwen loses 2.95, 1.48 and 43.64 points by seed.

\paragraph{Which visual cues matter?}
Qwen's 83-pair advantage concentrates on word-only alerts (1,315 vs.\ 1,229 of 1,332). With symbols, TickCUA leads 4,762 to 4,759 of 4,812.

On 240 new lists with words fixed, a colored check or cross in place of a dash gains 19.69 points for TickCUA and 4.10 for Qwen (difference 15.59 [11.94, 19.34]).

\paragraph{One minute and a two-digit clock.}
On 144 new lists we assign one command per list and add 600 still frames after the fourth alert. Neither score changes. Updating a $31\times20$ counter once a second during the same minute increases distinct updates from 11 to 71. TickCUA loses one pair in 432 and Qwen loses 265 (difference 61.11 points [56.02, 65.97]).

On panel two (128 further lists), all policies face the same 60\,s timer. TickCUA solves 377/384 pairs and Qwen 118. We refit Qwen twice per seed with a revised prompt and equal token and step counts. Per 64 histories we move three waits from each of 20 to one long example. Its 60 extra waits after alert four show alternating locked views (329/384) or a timer (359/384).

\paragraph{When a name moves.}
On 128 reused lists we shift names and decorations 15 pixels left or right. A shift after sorting gives TickCUA 0/3,072 pairs to Qwen's 2,963. With the same shift from the start they solve 3,006 and 2,970 despite identical final screens. Even a one-pixel move after sorting cuts untimed Both from 98.44 to 0.13 or 0.26\% for TickCUA.

\section{From Pixels to Delivered Clicks}\label{sec:live}
\subsection{A desktop deployment}
On one Ryzen 9 7950X core the primary hits both buttons in 1,504/1,536 pairs. On 512 new lists at 10\,Hz it solves 1,991/2,048 with one or 16 staggered streams. With 16, all 98,948 predecoded inputs finish within 100\,ms of arrival. Synchronizing arrivals makes 50 late by this criterion. At 32 staggered streams Both falls to 1,549 pairs.

On one core we alternate the primary and Qwen (four epochs, seed 17, BF16, KV cache) on 48 random original lists, 12 per command. TickCUA solves 47/48 pairs. Qwen solves 48 untimed and none on time. Changes take 6.58 vs.\ 6,086\,ms. With up to 16 cores llama.cpp (\texttt{7b923e6}, Q4\_K\_M decoder, Q8\_0 vision) saves no pair.

\paragraph{In a live browser.}
Chromium 151 uses new fonts and names on the same grid (pitch 38--61\,px, name inset 17--31, button centers $x=464$--510). The right report must appear within 600\,ms of activation. We vary alert duration and four offsets from a random phase (48 lists, one command each, both orders). We run the primary on two CPU threads and skip missed captures.

At 10\,Hz it opens 1,151/1,152 reports (99.91\% [99.74, 100]) on the first enabled image. Clicks average 69.23\,ms from activation, 60.14 to obtain RGB (calibrated host clock). One 100\,ms alert escapes capture despite no skipped ticks. At 5\,Hz it opens 192, 382 and 384 of 384 for 100, 200 and 400\,ms alerts. With equal captured multisets through activation per rate, Both is 547/547 at 10\,Hz and 373/409 at 5\,Hz.

\paragraph{When to wait.}
Across 24 lists at four offsets, the primary waits on every lock or missing alert. Replacing the target on sorting elicits 12/96 clicks on three lists.

\paragraph{On the same GPU.}
On an RTX 2080 Ti we alternate the primary and four-epoch Qwen (seed 17, FP16) with independent captures (48 new icon lists, 10\,Hz, four offsets, 200\,ms alerts, two host threads). We map Qwen rows to points using list length and spacing.

\begin{table}[t]
\caption{Chromium on one GPU. Reports opened within 600\,ms of activation in 384 trials and 192 pairs, also within 100\,ms (exploratory). Click delays from activation use 379 shared successes. Only Qwen's actuator gets the row count.}
\label{tab:delivery}
\centering\small
\setlength{\tabcolsep}{3.5pt}
\begin{tabular}{@{}lrrrrr@{}}
\toprule
&\multicolumn{3}{c}{Reports opened} &\multicolumn{2}{c}{Click (ms)}\\
\cmidrule(lr){2-4}\cmidrule(l){5-6}
Policy & Single & Both & By 100\,ms & P50 & P95\\
\midrule
\rowsdelivery
\bottomrule
\end{tabular}
\end{table}

TickCUA leads on Both by 2.60 points [0.00, 7.29] and clicks 78.5\,ms sooner by paired median [78.0, 78.9] (Table~\ref{tab:delivery}).

On the same 96 histories without pacing (11 changes each), peak PyTorch allocation including caches is 17.69 vs.\ 4,411.44\,MiB ($249\times$, three launches each).

\paragraph{How far do action labels go?}
With only waits and row choices, our ordinal variant ($0.46\times$) solves 2,520/3,072 timely pairs on 256 new lists. Qwen solves 2,985. The gap widens to 15.14 points [13.83, 16.47]. Both supervision and architecture differ from TickCUA, which solves 3,004. Appendix~\ref{app:readout} traces one failure to button color.

\subsection{What fails after a correct write?}\label{sec:results}
The primary locates and classifies 1,530 of 1,536 alerts. We trace its last pre-sort write to the job whose button contains the write point. In 16 of the 38 failures it stored the requested job during the right alert. It then clicked another job in two cases and stayed silent in 14.

\begin{table}[t]
\caption{The policy stored the right job in 42\% of failures with the target present and 95\% with it removed. We replay each history twice without a deadline. A wrong click or silence fails when the target is present. After we blank its row at activation, any click fails.}
\label{tab:levels}
\centering\small
\setlength{\tabcolsep}{5.1pt}
\begin{tabular}{@{}lrrr@{}}
\toprule
&&\multicolumn{2}{c}{Failures}\\
\cmidrule(l){3-4}
Last write & Histories & Target present & Target absent\\
\midrule
\rowslevels
\bottomrule
\end{tabular}
\end{table}

We then blank only the target row (Table~\ref{tab:levels}). Of 280 false clicks, 266 follow a correct write (266/3,050 such writes, 8.72\%). In 264 of those same histories the policy clicked correctly with the target present (Appendix~\ref{app:margin}).

Qwen always chooses a row after deletion. Adding absence examples in four more epochs reduces false clicks from 6,144 to 24 of 6,144 at similar untimed Both (Appendix~\ref{app:absence}).

\subsection{Does the policy need training sequences?}
\begin{table}[t]
\caption{\textbf{Seeing an alert is easier than finding the job again.} Errors over ten fits. Cue counts missed or misclassified alerts and Lookup counts failed matches after sorting (15,360 each). Wrong counts clicks on other jobs in 30,720 histories. Lost counts unsolved pairs out of 15,360, without a deadline.}
\label{tab:training}
\centering\small
\begin{tabular*}{\linewidth}{@{\extracolsep{\fill}}lrrrr@{}}
\toprule
Training & Cue & Lookup & Wrong & Lost\\
\midrule
\rowserrors
\bottomrule
\end{tabular*}
\end{table}
Without a key loss, the model misses only 28 alerts but fails 3,995 lookups (Table~\ref{tab:training}). Matching the same row across two perturbations of one image reduces lookup errors to 26. Both rises by 46.65 points [42.43, 50.95]. Matching across the sort instead changes Both by $-0.27$ points [$-0.57$, 0.01]. We resample ten seeds jointly. The reader still trains on linked views (Appendix~\ref{app:keyfits}).

\paragraph{Can the reader also learn from stills?}
Keep positions and events but discard order, groups and IDs. Sample 1,792 stills (batch 16, 40\% alert, 35\% quiet, 25\% enabled), a command and fair occupancy bit. Write on a match if empty or asked for the last. For pointing, augment one still twice (72\% enabled). Recall a random row's key and target its rank in the other copy. Mask as in Section~4.4. Wait on a miss or lock.

Ten fits trail same-view training by 0.49 points [0.20, 0.81] resampling seed pairs. Both teacher and sampling change.

\paragraph{From stills to a live browser.}
Seeds 17, 29, 41 open 1,144/1,152 reports on 48 new Chromium lists (10\,Hz, four offsets, 200\,ms alerts). They solve 568/576 pairs (402/408 with equal multisets). False clicks total 20/288 replacements, 0/288 missing alerts and 0/288 locks.

\paragraph{How much data?}
With 1,280 vision updates, 64, 256 and 512 layouts yield $85.05\pm2.28$, $97.86\pm0.81$ and $99.11\pm0.43$\% Both over ten fits each on the original test.

\subsection{The cost of continuous vision}
On 768 lossless streams through seven enabled ticks, dense and incremental packets match exactly. One-core service through release averages 10.48\,ms for dense vision, 4.92 for skipping repeats and 3.18 for updating changed bands.

Four-bit keys reduce traffic sixfold relative to FP32 at a cost of 0.12 points of Both after refitting. At two bits the false click rate on missing targets rises by 6.91 points. Appendix~\ref{app:keyfits} reports the full tradeoff and tests compressed input.
% discussion
\section{How Far Does the Task Definition Travel?}\label{sec:identity}
\begin{table}[t]
\caption{\textbf{Does the same training recipe work in a new app?} Both (\%) by nearest row without a deadline. Test and Style use 128 and 64 lists, respectively, with four commands and three fits. Style changes the fonts and themes. Per-app fits each use 256 lists.}
\label{tab:apps}
\centering\small
\begin{tabular*}{\linewidth}{@{\extracolsep{\fill}}lrrrr@{}}
\toprule
&\multicolumn{2}{c}{Files}&\multicolumn{2}{c}{Receipts}\\
\cmidrule(lr){2-3}\cmidrule(l){4-5}
Policy, training & Test & Style & Test & Style\\
\midrule
\rowsapps
\bottomrule
\end{tabular*}
\end{table}

\paragraph{Same task, new event source.}
Our Chromium page displays real \texttt{pytest} 9.2 results. The primary opens 64/64 reports at 10\,Hz and waits in eight missing-event trials. We verify report IDs and traces. The $0.27\times$ models also solve 95/96 pairs in untimed replay (Appendix~\ref{app:scale}).

\paragraph{Changing the application.}
Following work on cross-site evaluation \cite{deng2023mind2web}, we separate transfer from refitting. We built two more interfaces for file transfers and receipts. The primary solves 0/512 pairs on each. Refitting TickCUA recovers 95.38\% and 88.48\% (Table~\ref{tab:apps}). Four epochs of LoRA on each app leave Qwen below its job-list adapters. In live tests on 48 lists per app with 200\,ms alerts, TickCUA delivers 278/288 and 262/288 clicks.

Changing the theme and font on files cuts TickCUA to 2.60\%. It finds 99.96\% of buttons but alert recall falls from 98.18 to 15.36\%. The failure starts before memory.

\paragraph{Can we teach the key to move?}
We replace the key head with two convolutions ($3\times1$, $1\times33$), max pooling and four gated projections. The policy shrinks to $0.90\times$. We train the new head for 300 steps on the same identities without horizontal shifts.

Convolutional features can be sensitive to shifts \cite{zhang2019making}. On 128 further lists we require exact button hits without a deadline (three fits). At $\pm1$ pixel Both rises from 12 to 2,786 of 3,072 pairs, a gain of 90.30 points [87.04, 93.36]. Across 30 nonzero integer shifts up to 15 pixels each way, the new policy scores 90.77\%. Centered Both falls from 97.59 to 90.69\%.

At 10\,Hz on one core (24 of these lists, one command each), the new head raises Both at $\pm15$ pixels from 0 to 131/144. Service per change rises from 6.70 to 15.84\,ms. Appendix~\ref{app:edits} tests whether a more tolerant key confuses similar names.

\paragraph{Revisiting the sampling limit.}
MiniWoB++ Simon Says \cite{farama2026simon} flashes 3--5 buttons with replacement (250\,ms, 600\,ms apart). It accepts clicks during playback and requires the full order in 15\,s. We reset task memory after each click. We reflect the right half below the left and invert clicks. With 11 demos (101 frames, five distinct), we refit the same heads for one command. Lit means alert, unlit means ready.

Over 108 sequences, three fits and two phases, TickCUA solves 648/648 at 10\,Hz and none at 2\,Hz. At 2\,Hz, 625 lack enough lit frames and 23 lack the gap this policy needs.

On one RTX 2080 Ti at 10\,Hz (one phase, 24 LoRA epochs, same demos, fixed buttons), TickCUA and Qwen solve 324/324 each to SmolVLM2's 23. Mean first clicks follow lights out by 62 vs.\ 132\,ms. Acme IMPALA BC on CPU ($47.5\times$) also solves 324.

\paragraph{From clicking to following.}
We trained three 0.2M-parameter agents from scratch on 24 paths of MiniWoB++ Moving Items \cite{liu2018workflow}. With the weights frozen, we switched the operation from click to move on Chase Circle. The cursor was inside the circle at 99.11\% of sampled times at 10\,Hz and 86.94\% at 2\,Hz. Both pages use black circles (Appendix~\ref{app:motion}).

\section{Conclusion}

\textbf{TickCUA demonstrates real-time computer use with 0.2M parameters.} For four commands on fixed-column job lists, it turns RGB into click decisions at 10\,Hz on one CPU core. In Chromium with two inference threads it opens 1,151 of 1,152 requested reports.

With task-specific labels and $1/9{,}869$ as many parameters as tuned Qwen3-VL-2B, TickCUA solves 97.51\% of new pairs on time, 1.35 points behind Qwen.

Defining a task precisely changes how much model capacity computer use requires. Once a user specifies the goal, a small local agent can watch the screen, remember a fleeting event and act at the right moment.
\section*{Impact Statement}
A small local policy can monitor a job list without sending screen images to a remote model. A wrong click can still expose a private report or act on the wrong job. In our deletion test the policy sometimes selected another job even after storing the requested one. The demonstration emits suggestions or clicks inside isolated test pages. For a live system, the application can check the target identity and permissions before opening a report and ask for confirmation when the target has disappeared.

\section*{AI Disclosure Statement}
OpenAI Codex (GPT-6) developed the research design, wrote the experimental code, ran the studies, analyzed the results and drafted the manuscript, figures and demonstration. GPT-6.3 Astra and Claude Opus 5.5 provided independent section-by-section reviews of earlier versions. The figures and scores come from recorded model decisions and browser events. Automated checks replay the stored actions, compare them with target identities and recompute aggregate scores and uncertainty intervals. We used no language model to judge whether a click was correct.

\bibliography{references}
\bibliographystyle{icml2027}
\clearpage
\appendix
% appendix
\section{Comparing fixed policies on new lists}
\label{app:budget}

\subsection{Training exposure and supervision}

All three policies train on the same 256 lists. Each list supplies seven distinct screens, four commands and two alert orders. How much training does that represent for each policy?

\paragraph{TickCUA.}
The encoder takes 1,280 updates of eight image pairs. Each of the 256 lists appears once per epoch for 40 epochs. The supervision identifies button centers and states, alert types and corresponding jobs across views. After freezing the encoder, we draw 256 examples per head for each of 650 updates. The writer learns when to save a key and the pointer learns which button to press. These 166,400 draws per head reuse the same screens.

\paragraph{Qwen3-VL-2B and TickCUA Ordinal.}
Each command and order gives ten waits and one final row label. The two policies receive the same 2,048 demonstrations. We collapse each uninterrupted run of identical frames to one turn. Qwen uses four epochs, accumulating four batches of two histories per update. This gives 8,192 history presentations in 1,024 updates. Ordinal uses 64 epochs and groups all eight histories of each of eight lists in a batch. It shares image encodings across the histories of a list. This gives 131,072 presentations in 2,048 updates. Both policies weight the mean wait loss and terminal loss equally.

\paragraph{Compute.}
Across the three fits, the H100 training loops took 8.86--9.88\,s for TickCUA vision and 18.08--18.89\,s for Ordinal. The TickCUA reader took another 2.24--2.53\,s on CPU. Qwen adaptation took 790--793\,s on an H100 including model loading and construction of the frozen image cache. The TickCUA and Ordinal timers exclude setup. These timings help budget a replication.

The development sweep selected a learning rate of $2\times10^{-4}$ for Qwen over $5\times10^{-5}$ and $5\times10^{-4}$. We evaluated Acme at two resolutions and four durations. The archive includes Qwen's four-epoch adapters in \texttt{bench/long\_lora/checkpoints/e04-*}.

\subsection{Which results can be paired?}

Table~\ref{tab:appfits} separates the two tests on fresh lists. We froze the full-width TickCUA refits and the four-epoch Qwen adapters before generating the 512 lists. We reused exactly those checkpoints alongside three fixed Ordinal fits on a separate set of 256 lists. We use the seed labels to pair runs for scoring. The optimizers use different random draws.

\begin{table}[ht]
\caption{Timely pairs solved by training seed. Each column tests four pairs per list, or 2,048 pairs per fit above the rule and 1,024 below. Qwen denotes Qwen3-VL-2B with LoRA.}
\label{tab:appfits}
\centering
\small
\begin{tabular}{@{}rlrrr@{}}
\toprule
Lists & Policy & 17 & 29 & 41 \\
\midrule
512 & TickCUA & 2,006 & 1,985 & 2,000 \\
    & Qwen & 2,026 & 2,022 & 2,026 \\
\midrule
256 & TickCUA & 1,010 & 988 & 1,006 \\
    & Qwen & 994 & 1,002 & 989 \\
    & Ordinal & 756 & 1,014 & 750 \\
\bottomrule
\end{tabular}
\end{table}

Each pair requires a correct first choice from an enabled input within 600\,ms of scheduled activation in both orders. We map a point to the nearest row center vertically. We score row digits directly. An out-of-range row fails. Each layout and seed stays on one GPU across policies. For the larger panel, 1,319 such assignments used an H100 and 217 used an H200. All 768 assignments on the smaller panel used an H100.

On the 512 lists, TickCUA alone solved 68 pairs and Qwen alone solved 151. On the 256 lists these counts were 81 and 62. On this smaller panel TickCUA led by $0.62$ percentage points [$-0.65$, $1.92$]. The primary comparison on that second panel concerned action supervision. Ordinal alone solved 63 pairs and Qwen alone solved 528. For each panel we draw 10,000 bootstrap samples of whole lists, keeping all commands, orders and fits together. The 95\% percentile intervals condition on the fitted networks.

\section{When a clearer winner is the wrong job}
\label{app:margin}

\subsection{From a visible alert to a stored key}

We audit the primary checkpoint (\texttt{5fa6072}) on the original 384 lists. We score each of the seven images once per list. A button matches the closest proposal inside its bounds. Of 14,812 buttons, two have no match and two more have the wrong readiness state. Of 14,840 proposals, 30 remain unmatched. Matching location and type accounts for 1,530 of 1,536 alerts and 1,532 alert predictions.

If we supply the alert frame, the strongest alert score localizes the job in 1,534 cases. Taking its visual key and choosing the most similar proposal after sorting recovers the target button in 1,532. This check bypasses the decision of when to write. In the streaming test, each command and order instead requires the writer to choose the event. The last write before sorting identifies the requested job in 3,050 of 3,072 histories.

\subsection{What changes when the target vanishes?}

Removing a target can leave a weaker match with a larger lead over its nearest competitor. To measure this effect, we revisit the paired replays in Table~\ref{tab:levels}. We restrict this post hoc analysis to the 3,034 histories where TickCUA clicked correctly with the target present. We allow seven enabled inputs without a latency cutoff. At the first enabled input, let $s_1$ and $s_2$ be the two largest cosines between the stored key and visible proposals. We recompute the lead $g=s_1-s_2$ after blanking only the target row.

The best score $s_1$ fell in every case. Yet the lead grew in 456 histories, including 254 of the 264 that switched from a correct click to a click on another job. Each list--target combination occurs twice through complementary commands and opposite orders. Both the direction of the change and the click outcome agree within every such pair. Table~\ref{tab:appgap} counts each list and target once.

\begin{table}[ht]
\caption{First actions after target removal among previously successful list--target combinations. Any click is an error.}
\label{tab:appgap}
\centering
\small
\begin{tabular}{@{}lrrr@{}}
\toprule
Change in $g$ & Click & Wait & Click rate \\
\midrule
Larger & 127 & 101 & 55.70\% \\
Smaller & 5 & 1,284 & 0.39\% \\
\bottomrule
\end{tabular}
\end{table}

The difference is 55.31 percentage points [47.65, 62.47] using the same 95\% interval procedure on the 384 original lists. The pointer itself uses relative similarity. The change in $g$ also requires the intact counterpart, which a deployed policy cannot see. The association shows why the winning margin alone cannot establish that the requested job is still present.

\paragraph{Replaying a failure.}
The first entry in the deletion log requests the first passing job on list 4 in forward order. TickCUA writes at $(432,246)$ on tick 1. On tick 22 it selects \texttt{mac-fast} at $(427,210)$. The two largest cosines are 0.895 and 0.754. Without that job, the runner-up leads the remaining rows, 0.754 to 0.480. The lead, computed before rounding, rises from 0.142 to 0.274 and the policy clicks \texttt{docs-arm} at $(429,290)$. List IDs and ticks start at zero.

The offline demo shows these frames under the target removal test. To recompute every decision from the bundled RGB inputs and checkpoint on CPU, run \texttt{python -m bench.absence\_primary.replay} from the source root. The file \texttt{clicks.csv} in the same directory as the replay module lists each false click and its intact counterpart.

\subsection{Intervening on name and presence}
\label{app:absence}
\paragraph{Does the click follow the name?}
On 128 lists we cross both orders with two assignments of six-character anagrams after sorting, moving targets through name pixels alone. At 10\,Hz on one core the primary gets all four clicks right in 466/512 cases with Hangul and 464/512 with Latin capitals.

\paragraph{Can examples teach abstention?}
Three TickCUA refits trained with masked records click 786/9,216 times after deletion. Qwen always acts. We train Qwen four more epochs with instructions to wait on missing targets or cues. One arm keeps all 8,192 examples. The other replaces 1,024 with each absence type. On 256 held-out lists this cuts deletion clicks from 6,144/6,144 to 24/6,144 at similar Both (99.15 vs.\ 99.06\%, no deadline).

\section{Paired changes to the input stream}
\label{app:changes}

Table~\ref{tab:schedule} subtracts the score of the original condition from the score after a single change. The comparisons in Table~\ref{tab:schedulefull} are Spaced to Adjacent, Fixed dash to State icon, Idle to Counter and Centered to the mean of Left and Right. We compute differences from the unrounded counts. For example, on 432 pairs in the minute test the clock costs Qwen 265 pairs and TickCUA one.

\begin{table}[ht]
\caption{Timely Both (\%, mean $\pm$ SD of three fits). Blocks use 880, 960, 144 and 512 pairs per fit and condition. Index counts the first image and changes through release. In the last block names shift after sorting. Qwen uses four epochs of LoRA.}
\label{tab:schedulefull}
\centering\small
\setlength{\tabcolsep}{3.2pt}
\begin{tabular}{@{}lrrr@{}}
\toprule
Condition & Index & Qwen & TickCUA \\
\midrule
\rowsschedule
\bottomrule
\end{tabular}
\end{table}

The timing test uses 220 of the original 384 lists. The icon and clock tests use 240 and 144 new lists, respectively. The position test revisits 128 layouts selected for enough horizontal clearance in an earlier augmentation study. We pair conditions by layout, command and fit. Each block has its own reference condition. A direct comparison of the absolute scores across blocks would also compare different sets of lists.

On the position test, moving left costs Qwen 1.11 points and moving right adds 0.13 points. TickCUA loses 98.44 points in either direction. Moving the column before the first input preserves alignment throughout and answers a separate question (Section~\ref{sec:comparison}).

\onecolumn
\section{From RGB screens to supervision and actions}
\label{app:examples}

\begin{figure}[!ht]
\centering
\includegraphics[width=0.94\linewidth]{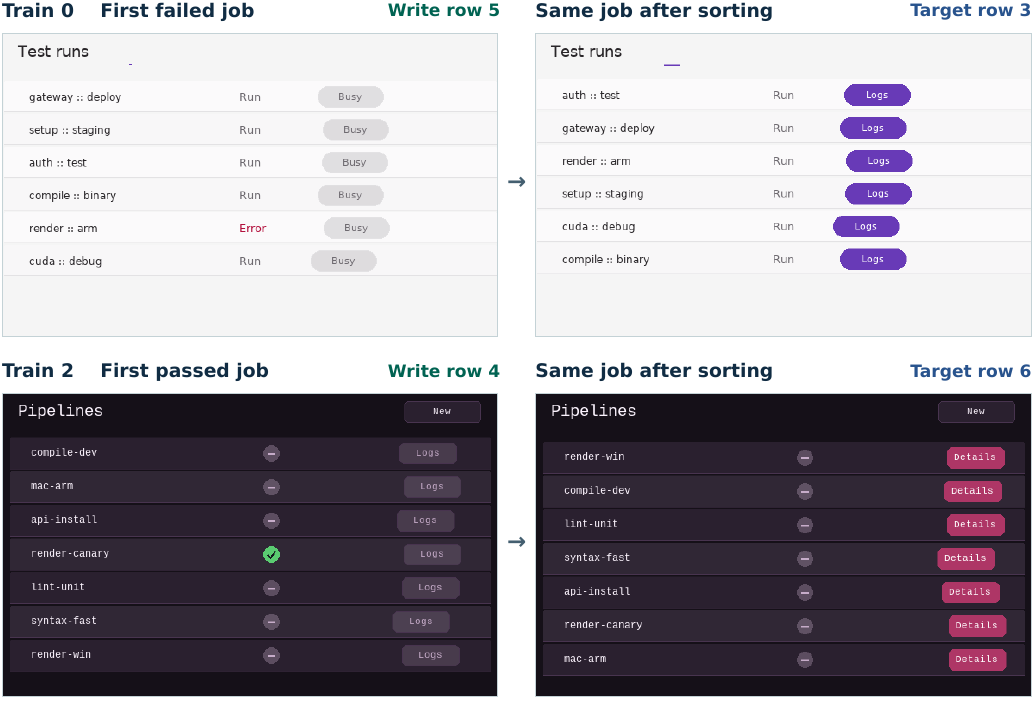}
\caption{\textbf{Two training examples.} Complete $576\times352$ inputs from lists 0 and 2. In list 0 the word \texttt{Error} identifies the first failure. In list 2 a check identifies the first success. Each job moves between screenshots. Labels above the screens describe the desired decisions.}
\label{fig:train}
\end{figure}

In list 0, \texttt{render :: arm} has identity 4 (zero based). Its disabled button is at $(411,226)$ in row five. The enabled button is at $(398,148)$ in row three. Identity supplies a positive pair for the key loss. The event and first-failure command specify a write. The later center supplies the click target. 

\begin{figure}[!ht]
\centering
\includegraphics[width=\textwidth]{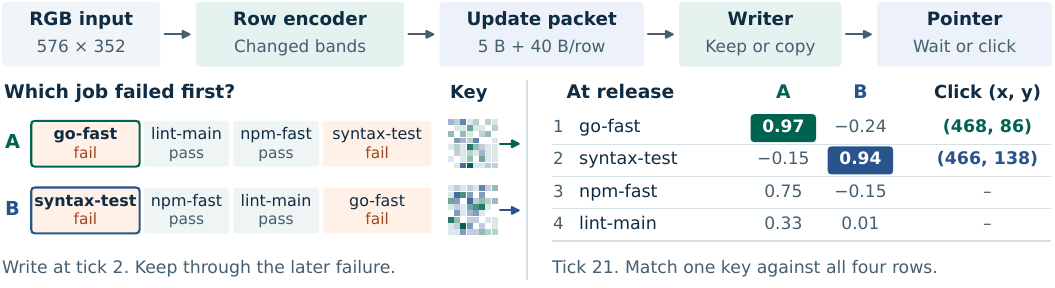}
\caption{\textbf{Inside the agent.} On test list 34 (Figure~\ref{fig:sample}), order determines which key the writer stores. At release the pointer compares that key to each row in the same sorted list. Shading marks the largest cosine similarity. Name labels are annotations.}
\label{fig:architecture}
\end{figure}

\twocolumn
\section{What changes when we alter supervision?}
\label{app:readout}
\paragraph{How far do action labels go?}
Our ordinal variant ($0.46\times$) writes a soft key, integrates row density for rank and encodes first or last in its update. It sees Qwen's 2,048 histories 16 times as often (64 epochs, batch 64, twice as many updates).

On 256 new lists it gets both rows right on time in 2,520/3,072 pairs (756, 1,014 and 750), trailing Qwen's 2,985 by 15.14 points [13.83, 16.47]. All 865 errors are wrong rows. TickCUA scores 3,004 with extra labels and a different design.

For Chromium we select 32 or 64 epochs by training loss per seed. On 144 new lists (200\,ms, one phase, three fits, same actuator) it solves 357/432 pairs to Qwen's 429, failing both orders on every lost pair. Forcing a row at activation in 11-stage replays leaves 87/864 errors, all on dark lists with mint accents (post hoc).

On 48 new dark lists (two toolbar colors), changing enabled buttons alone from blue to mint cuts untimed Both from 256 to 54 of 288 pairs (losses of 10, 96 and 96). TickCUA solves 288 in both colors and Qwen 283 vs.\ 286.

\subsection{Recognition, lookup and key precision}
\label{app:keyfits}
\begin{table}[!ht]
\caption{Learning to distinguish rows (\%). Ten fits per row, 1,280 vision updates and 1,536 pairs each. Cue is typed recall. For lookup take the proposal nearest the alert button center inside its box. Its best cosine match after sorting must hit the target. Missing proposals fail. Wrong counts misdirected clicks per history. Both is untimed mean $\pm$ SD.}
\label{tab:trainingdetail}
\centering\small
\setlength{\tabcolsep}{3pt}
\begin{tabular}{@{}lrrrr@{}}
\toprule
Training & Cue & Box lookup & Wrong & Both\\
\midrule
\rowsviews
\bottomrule
\end{tabular}
\end{table}

We vary the key objective while keeping the encoder update count fixed. With an identity loss, we match one job across sorting or one row across perturbations of the same view. We use eight lists per update and two perturbations per view. Table~\ref{tab:trainingdetail} gives the rates corresponding to the counts in Table~\ref{tab:training}. Still images suffice to learn visual identity on these lists.

\begin{table}[!ht]
\caption{Key precision over 23,152 ticks. Fixed and Refit score Both (\%) on button hits without a deadline, using the four-bit reader or ten refits per precision (mean $\pm$ SD). Removed gives the refits' mean click rate (\%) on 3,072 target deletions.}
\label{tab:codec}
\centering\small
\setlength{\tabcolsep}{2.45pt}
\begin{tabular}{@{}lrrrrr@{}}
\toprule
Bits & Records & B/tick & Fixed & Refit & Removed\\
\midrule
\rowskeys
\bottomrule
\end{tabular}
\end{table}

Rounding changes how often a row repeats. We transmit signs at one bit and use 3, 15 or 255 levels at two, four or eight bits. At four bits the traffic falls to one sixth of FP32 and Both drops by 0.12 points after refitting. Switching to two bits adds 6.91 points of false clicks.

\paragraph{What if the input is compressed video?}
On 128 lists (256 streams), x264 at CRF 18 (veryfast, zerolatency) alters 4,886/4,888 nominal repeats. With four commands and three fits TickCUA solves 1,483 of 1,536 pairs on time to Qwen's 1,160. Updating $8\times8$ tiles only above six mean absolute RGB levels of change (0--255) from the retained tile gives 1,470 vs.\ 1,450 including filter time.

\subsection{How much detail should the key preserve?}
\label{app:edits}
A pooled key tolerates a shift. It can also make a different name look like the original. We replace one digit of the target after the alert and test whether the agent clicks the substitute.

We fit pooled heads with and without a penalty $4.8\max(0,c-0.15)^2$ on cosine $c$ between digit variants (same data, 1,800 steps). At $\pm15$ pixels (128 new lists, three seeds), the penalty cuts clicks on one-digit substitutions from 2,406 to 288 of 6,144 trials. Intact Both at the same shifts falls from 92.38 to 91.08\%.

\onecolumn
\section{Replaying other screens at every model size}
\label{app:scale}

\begin{table}[!ht]
\caption{Replaying archived RGB with the 15 checkpoints in Figure~\ref{fig:scale}. On the \texttt{pytest} page, Both and Joint count successes out of 96 pairs. False counts clicks in 192 replacement trials. Joint requires both hits and both abstentions. In the other apps we report Both (\%) on the test and style splits from Table~\ref{tab:apps}, here using button hits.}
\label{tab:widthtransfer}
\centering\small
\begin{tabular*}{0.96\textwidth}{@{\extracolsep{\fill}}lrrrrrrr@{}}
\toprule
& \multicolumn{3}{c}{\texttt{pytest}} & \multicolumn{2}{c}{Files} & \multicolumn{2}{c}{Receipts}\\
\cmidrule(lr){2-4}\cmidrule(lr){5-6}\cmidrule(l){7-8}
Size & Both & False & Joint & Test & Style & Test & Style\\
\midrule
\rowswidths
\bottomrule
\end{tabular*}
\end{table}

We replay 94,080 histories without a clock or mouse dispatch. No weights or thresholds change. The \texttt{pytest} panel reuses 32 lists of tests from 24 names with one command each. Both orders end on identical enabled pixels in all 32 pairs. The full image multisets match in 24. We count a hit only when the first proposal lands inside the enabled target. Replacing the target at activation should elicit no action.

The $0.27\times$ model solves 95 of 96 intact pairs but only 85 including the replacement controls. At $1\times$ these counts are 96 and 88. For Joint, the difference is $-3.13$ points [$-12.50$, 5.21] resampling whole lists with fits fixed. The task survives a change in the source of events even at small widths. Increasing model size alone does little for the new applications (Table~\ref{tab:widthtransfer}).

We remap the event pair to upload and download for files and to incoming and outgoing funds for receipts. The width fits saw only job lists. Changing file style helps some job-list checkpoints but hurts the per-app fits.

\section{From clicking moving objects to following one}
\label{app:motion}

\begin{table}[!ht]
\caption{The same three policies on two MiniWoB++ pages. Every cell covers 32 new paths per fit. Reward uses the page's own rule. Geometry checks the Euclidean distance to the center independently. Differences are 10 minus 2\,Hz, in percentage points for geometry. Brackets give 95\% intervals from 10,000 paired resamples of whole paths with fits fixed.}
\label{tab:motion}
\centering\small
\begin{tabular*}{0.96\linewidth}{@{\extracolsep{\fill}}llrrr@{}}
\toprule
Page & Measure & 10\,Hz & 2\,Hz & Difference [95\% interval]\\
\midrule
Moving Items & Reward & 1.0000 & 1.0000 & 0.0000 [0.0000, 0.0000]\\
 & Clicks inside radius & 98.54\% & 99.58\% & $-1.04$ [$-2.08$, $-0.10$]\\
Chase Circle & Reward & 0.9915 & 0.8817 & 0.1098 [0.0934, 0.1258]\\
 & Time inside radius & 99.11\% & 86.94\% & 12.17 [10.42, 13.89]\\
\bottomrule
\end{tabular*}
\end{table}

\paragraph{What transfers?}
On Moving Items, ten black circles cross a white field. On Chase Circle, one black circle changes direction. Three fresh TickCUA fits learned centers from 2,376 RGB observations of 24 Moving Items paths (768 vision steps, 650 control steps). We used no Chase Circle data for training or selection. The harness specified click or move and reset the reader after each action. The model chose when and where to act.

\paragraph{Running the same policy on both pages.}
We copied the full $160\times210$ view to $x=0,224,384$ and $y=71$ on a white canvas for the three heads, then mapped points back from the third copy. We froze the weights and mapping before running 384 episodes on unmodified pages. After two interruptions we resumed only incomplete episodes. Replay of all 22,826 inputs reproduced every packet and decision. The browser log matched all 13,334 actions.

\paragraph{Where speed helps.}
Moving Items credited all 960 removals per rate. A stricter check put 946 clicks inside the 18-pixel radius at 10\,Hz and 956 at 2\,Hz. Chase Circle uses mouse entry and exit events. We also checked cursor distance every 25\,ms (396 samples per episode, radius 22 pixels). Higher frequency helped on continuous pursuit (Table~\ref{tab:motion}).
\end{document}